\documentclass[jimaging,article,submit,pdftex,moreauthors]{Definitions/mdpi}

\firstpage{1}
\pubvolume{1}
\issuenum{1}
\articlenumber{0}
\pubyear{2026}
\copyrightyear{2026}
\datereceived{ }
\daterevised{ }
\dateaccepted{ }
\datepublished{ }

\usepackage{bm}
\usepackage{pifont}
\usepackage{pgfplots}
\usepackage{pgfplotstable}
\pgfplotsset{compat=1.17}
\usetikzlibrary{arrows.meta,positioning,fit,backgrounds,calc,patterns}

\newcommand{\method}{I-CVA}
\newcommand{\cmark}{\textcolor{green!55!black}{\ding{51}}}
\newcommand{\xmark}{\textcolor{red!75!black}{\ding{55}}}
\definecolor{icvablue}{rgb}{0.21,0.49,0.74}

\Title{I-CVA: Identity-Initialized Cross-View Adaptation for Compact Multimodal Models}

\Author{Tejas Vyas, Christopher Indris, Leihan Chen, Alaa Asfour, Guanghui Wang}

\AuthorNames{Tejas Vyas, Christopher Indris, Leihan Chen, Alaa Asfour and Guanghui Wang}

\address{Department of Computer Science, Toronto Metropolitan University, Toronto, ON, Canada}

\abstract{Compact multimodal language models struggle with spatial and cross-view reasoning, and parameter-efficient fine-tuning, the affordable remedy, can damage the pretrained model. On Gemma-4-E4B-it, LoRA trained on multi-image spatial data degrades all five benchmarks we evaluate, costing $10.67$ points on MindCube and $9.26$ on BLINK, and collapses on the trained capability itself, answering every BLINK Multi-view Reasoning question with one option; on Qwen2.5-VL-3B it loses $4.33$ points on MindCube. We present \method{}, which refines each view against the preceding one with recurrent gated cross-attention at the vision--language interface of a frozen backbone. Its residual scale is initialized to zero, so training starts from exactly the pretrained model, and single-image inputs bypass the module. Across five benchmarks and both backbones, \method{} keeps aggregate accuracy within $0.7$ points of the pretrained model, and stays this close on every benchmark evaluated over three training runs, with a small target-category gain in every run on Qwen2.5-VL-3B ($+1.50\pm0.75$ points, not statistically significant), so we present it as limiting negative transfer. A mixing-rule ablation finds that the identical module, admitted through a convex gate instead of the zero-initialized residual, reproduces the collapse, costing $37$ points on appearance matching against at most $3$ for the residual.}


\let\linenumbers\relax 
\begin{document}

\section{Introduction}

Multimodal large language models perform well on general vision-language tasks but struggle with spatial reasoning: 3D geometry, object permanence under viewpoint shifts, and camera motion~\cite{fu2024blink,yang2026mmsi}. The dominant projection paradigm is one factor: 2D patches from a pretrained encoder~\cite{radford2021clip,zhai2023siglip} are mapped to a flat sequence of language embeddings, discarding information about the camera's 3D motion. Two strategies are common to mitigate this: \textit{data scaling} on large geometric corpora~\cite{xu2026multispatial} and \textit{auxiliary encoders} attached to the pipeline~\cite{wu2025spatialmllm}. Both require budgets or modules that are impractical for compact deployment.

Parameter-efficient fine-tuning is the standard approach under a consumer-level budget. We show that it can cost accuracy even when the fine-tuned model shows no visible sign of failure. On Qwen2.5-VL-3B, rank-16 LoRA~\cite{hu2022lora} trained on multi-image spatial question answering stays fully format-compliant and matches the pretrained model on BLINK and two other benchmarks, but loses $4.33$ and $1.00$ points on MindCube and MMSI-Bench, respectively.

On Gemma-4-E4B-it (4.5B effective parameters, about 8B including embeddings), the same recipe fails much harder. The fine-tuned model answers every one of the 133 BLINK Multi-view Reasoning questions with the same semantic answer, scoring exactly that option's base rate, and its aggregate BLINK accuracy falls $9.26$ points. The training corpus offers a shortcut: $72.96\%$ of correct answers in its multi-image split contain the words \emph{left} or \emph{right}, near-balanced between the two. The fine-tuned model collapses onto one of them, and on this task, its answers no longer depend on the images (Section~\ref{sec:collapse}).

We propose \textbf{\method{}} (Identity-initialized Cross-View Adaptation, Figure~\ref{fig:architecture}) to address this. The backbone is frozen, and the coupler is the only trained component in the inference path. \method{} intercepts visual tokens after the vision encoder and performs recurrent gated cross-attention between consecutive views~\cite{vaswani2017attention}, returning the refined representation through a residual scaled by a scalar initialized to zero. At initialization, the adapted model is exactly the pretrained model. Inputs with fewer than two images bypass the module entirely.
The same collapse appears whether or not decoder weights are updated (Section~\ref{sec:gate}), which suggests that, in our runs, how the coupler's output is admitted matters more than where the capacity sits.

We evaluate on Qwen2.5-VL-3B-Instruct and Gemma-4-E4B-it across five spatial benchmarks. On both backbones, the pretrained model's behavior is preserved where the coupler does not run and largely preserved where it does: single-image predictions are identical by construction, and aggregate accuracy stays within $0.7$ points on every benchmark evaluated in each of three training runs (ViewSpatialBench in the original runs only), against LoRA's $9.26$-point BLINK collapse on Gemma. \method{} exceeds LoRA by $3.94$ points on Qwen MindCube. On BLINK Multi-view Reasoning, the net change is three items on each backbone ($+2.26$ points; exact McNemar $p=0.25$ and $0.61$), and over three training runs, it is small and consistent in direction only on Qwen; we therefore present \method{} as a way to limit negative transfer. We also report what this costs (small negative movements on non-target multi-image categories) and a matched inference control that bounds how much of the complete recipe is attributable to executing the adapter.

Our contributions are as follows:
\begin{itemize}
    \item We characterize negative transfer from spatial instruction tuning of compact multimodal models under a single-GPU, parameter-efficient recipe, showing that it reaches the targeted capability itself and is not an artifact of answer parsing.
    \item We propose \method{}, which places every parameter active at inference in a cross-view module and leaves the backbone frozen. Averaged over the eight Gemma-4 BLINK categories on which the coupler executes, LoRA loses $9.56$ points against the pretrained model, and \method{} loses $0.12$.
    \item We show that, in our runs, the same cross-view module stays close to or departs sharply from the pretrained model depending on which of two tested mixing parameterizations admits its output. Admitted through a convex gate, a learned average of the two paths, the identical coupler shifts toward a single answer option in every category where it executes and costs $37$ points on appearance matching, while admitted through the identity-initialized residual, it loses at most $3$ points.
\end{itemize}

\section{Related Work}

\subsection{Multimodal Large Language Models}
\label{sec:mllm}
Most MLLMs map visual features from pretrained encoders~\cite{zhai2023siglip,yan2026progressive} into the language model's token space via projection layers. Two architectures generally dominate this space: \textit{strictly modular} pipelines such as Qwen2.5-VL~\cite{bai2025qwen25vl} and Gemma~\cite{google2026gemma4}, where vision and language components are joined by a projection stage, and \textit{deeply fused} designs, such as Flamingo~\cite{alayrac2022flamingo}, which interleave cross-attention between visual and linguistic tokens throughout the decoder. Both families exhibit consistent weaknesses on spatial reasoning tasks~\cite{fu2024blink}. 

\subsection{Spatial Reasoning Enhancement}
Work on improving spatial reasoning in MLLMs falls within two categories. \textit{Data scaling} approaches train on large geometric corpora: Multi-SpatialMLLM trains on more than 27 million samples spanning 3D and 4D scenes~\cite{xu2026multispatial}. \textit{Auxiliary encoder and distillation} methods integrate 3D priors from external models or larger teachers: Spatial-MLLM attaches a geometry foundation model as a frozen encoder with space-aware frame selection~\cite{wu2025spatialmllm}, while Asfour et al.~\cite{asfour2026distilling} distill 3D spatial reasoning from a 7B teacher into a 2.29B student VLM using a geometry-grounded vision encoder and latent chain-of-thought tokens. These systems differ in backbone, data, and input modality, so we compare adaptation \emph{strategies} rather than systems: LoRA, a convex gate, and \method{} share a corpus, backbones, and evaluator, so differences between them isolate the adaptation recipe rather than the data or the evaluator. \method{} operates on 2D visual tokens alone, without external models or large-scale data. Two recent methods release compact checkpoints evaluated under the same public evaluator, which we use for external context in Section~\ref{sec:external}: SenseNova-SI, a data-scaling family spanning several backbones, and the raw-QA supervised baseline released with MindCube~\cite{wang2026mindcube}.

\subsection{Spatial Datasets and Benchmarks}
The SAT dataset~\cite{ray2025sat} provides multi-image spatial question-answering annotations suitable for injecting cross-view priors without external 3D modalities. On the evaluation side, BLINK reformulates fourteen perception tasks as multiple-choice questions spanning both single- and multi-image categories~\cite{fu2024blink}, and MMSI-Bench contributes 1,000 manually authored multi-image spatial questions~\cite{yang2026mmsi}. The EASI suite consolidates these and further benchmarks under a common evaluator~\cite{li2025easi}. We train on SAT-v2 and evaluate on EASI.

\subsection{Parameter-Efficient Adaptation and Negative Transfer}
LoRA enables low-rank weight updates without full fine-tuning~\cite{hu2022lora,chen2024superlora}; QLoRA combines low-rank adaptation with 4-bit quantization~\cite{dettmers2023qlora}, which is what makes training feasible on a single consumer GPU. For structural conditioning, zero-initialized techniques have proven effective: ControlNet uses zero-init convolutions for diffusion models~\cite{zhang2023controlnet}, and LLaMA-Adapter applies zero-init gating to language model prompts~\cite{zhang2024llamaadapter}. Both are based on residual connections~\cite{he2016resnet}. ReZero~\cite{bachlechner2021rezero} states the property it utilizes: a zero-initialized scale makes the augmented network exactly the original at initialization. Capability loss under instruction tuning is also established. SMoLoRA~\cite{wang2025smolora} documents a dual form of it in continual visual instruction tuning, in which models lose both visual understanding and instruction-following ability. The loss of instruction-following matches the answer-format degradation we measure. Recent work reports reasoning loss under visual SFT and names it a persistent ``reasoning tax''~\cite{ren2026reasoningtax}. Negative transfer, degradation relative to a no-transfer baseline~\cite{wang2019negative}, is easily hidden by aggregate reporting, and statistical guidance for model comparison emphasizes tests matched to the paired structure of predictions~\cite{dror2018significance}. \method{} applies these techniques at the vision-language projection interface and evaluates their effect with item-level paired comparisons and a matched inference-path control. Multi-task and multi-scale learning are also explored in the literature \cite{yu2024multi,yu2026yolo}.

\section{Materials and Methods}

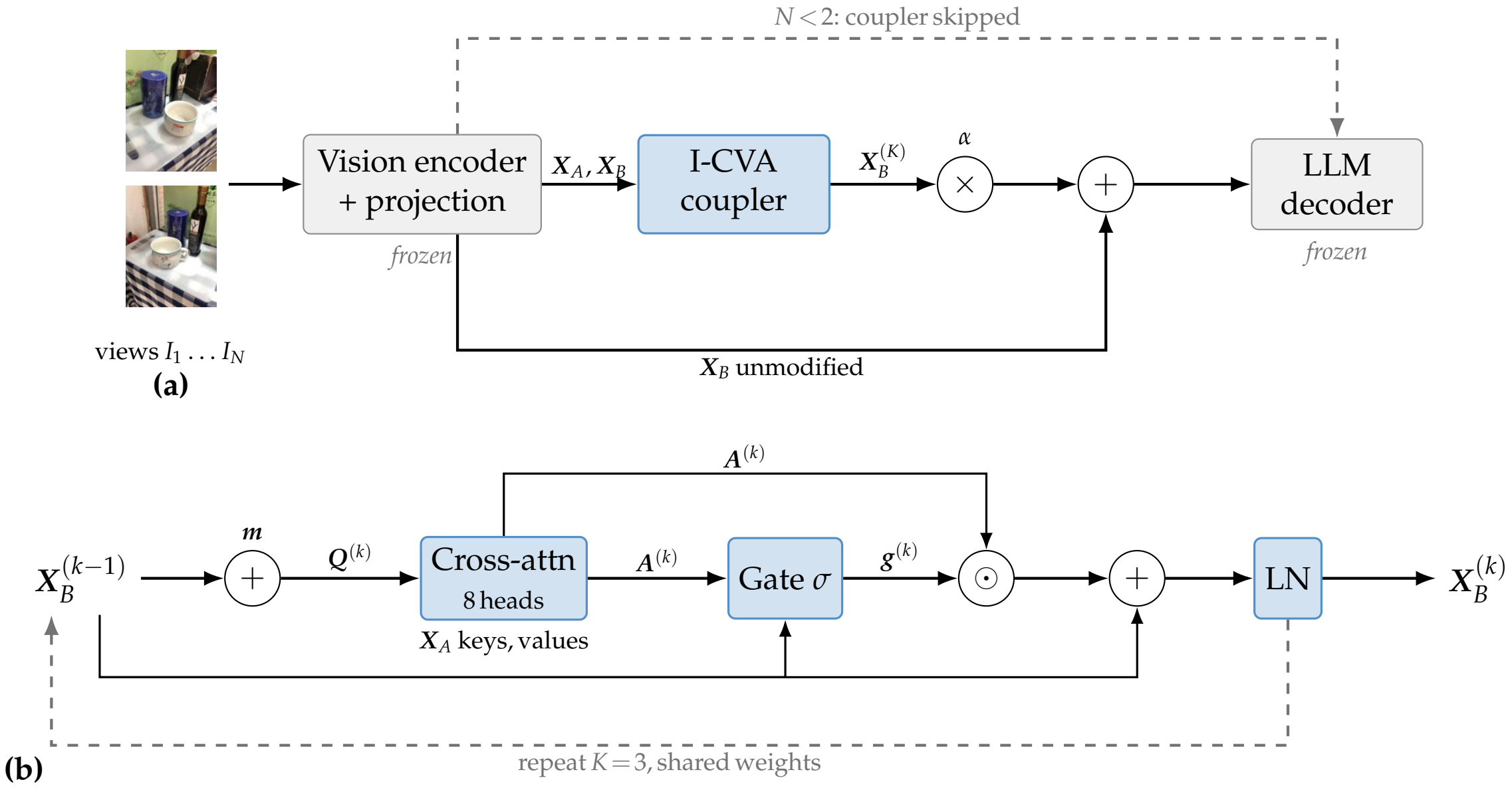
\begin{figure}[t]
\begin{adjustwidth}{-\extralength}{0cm}
\centering
\begin{tikzpicture}[
  font=\small, node distance=0mm,
  box/.style   ={draw,rounded corners=2pt,minimum height=9mm,align=center,inner sep=4pt},
  frozen/.style={box,fill=black!6,draw=black!45,minimum width=17mm},
  train/.style ={box,fill=icvablue!22,draw=icvablue!85,line width=0.6pt,minimum width=19mm},
  op/.style    ={draw,circle,inner sep=0pt,minimum size=5.5mm,fill=white},
  fl/.style    ={-{Latex[length=2mm]},thick},
  bypass/.style={-{Latex[length=2mm]},thick,dashed,black!55},
  lbl/.style   ={font=\scriptsize,inner sep=1.5pt},
  tag/.style   ={font=\scriptsize\itshape,text=black!55,inner sep=1.5pt},
]
\node (imgs) at (0,0) {\begin{tabular}{@{}c@{}}
  \includegraphics[width=9mm]{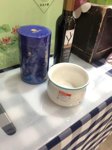}\\[0.3mm]
  \includegraphics[width=9mm]{fig/qual/thumb_2.jpg}\end{tabular}};
\node[lbl,below=0.5mm of imgs] {views $I_1\ldots I_N$};
\node[frozen] (venc) at (2.5,0) {Vision encoder\\+ projection};
\node[train]  (cpl)  at (5.6,0) {I-CVA\\coupler};
\node[op]     (mul)  at (7.9,0) {$\times$};
\node[lbl,above=0.5mm of mul] {$\alpha$};
\node[op]     (add)  at (9.3,0) {$+$};
\node[frozen] (llm)  at (11.6,0) {LLM\\decoder};
\node[tag,below=0.5mm of venc] {frozen};
\node[tag,below=0.5mm of llm]  {frozen};
\draw[fl] (imgs) -- (venc);
\draw[fl] (venc) -- node[lbl,above]{$\bm{X}_A,\bm{X}_B$} (cpl);
\draw[fl] (cpl) -- node[lbl,above]{$\bm{X}_B^{(K)}$} (mul);
\draw[fl] (mul) -- (add);
\draw[fl] (add) -- (llm);
\draw[fl] (venc.south) ++(0.35,0) |- ++(0,-1.15) -| node[lbl,below,pos=0.25]{$\bm{X}_B$ unmodified} (add.south);
\draw[bypass] (venc.north) ++(0.35,0) |- ++(0,0.95) -| node[lbl,above,pos=0.25]{$N\!<\!2$: coupler skipped} (llm.north);
\node[font=\small\bfseries] at (0,-2.0) {(a)};
\end{tikzpicture}

\vspace{2.5mm}
\begin{tikzpicture}[
  font=\small,
  box/.style   ={draw,rounded corners=2pt,minimum height=8mm,align=center,inner sep=3pt},
  train/.style ={box,fill=icvablue!22,draw=icvablue!85,line width=0.6pt},
  op/.style    ={draw,circle,inner sep=0pt,minimum size=5.5mm,fill=white},
  fl/.style    ={-{Latex[length=2mm]},thick},
  slim/.style  ={-{Latex[length=1.7mm]},semithick},
  lbl/.style   ={font=\scriptsize,inner sep=1.5pt},
]
\node (st)   at (0,0)    {$\bm{X}_B^{(k-1)}$};
\node[op] (qadd) at (1.7,0) {$+$};
\node[lbl,above=0.4mm of qadd] {$\bm{m}$};
\node[train] (xatt) at (4.2,0) {Cross-attn\\\scriptsize 8 heads};
\node[train] (gate) at (7.0,0) {Gate $\sigma$};
\node[op] (odot) at (9.0,0) {$\odot$};
\node[op] (radd) at (10.5,0) {$+$};
\node[train] (ln) at (12.0,0) {LN};
\node (out) at (13.9,0) {$\bm{X}_B^{(k)}$};
\draw[fl] (st) -- (qadd);
\draw[fl] (qadd) -- node[lbl,above]{$\bm{Q}^{(k)}$} (xatt);
\draw[fl] (xatt) -- node[lbl,above]{$\bm{A}^{(k)}$} (gate);
\draw[fl] (gate) -- node[lbl,above]{$\bm{g}^{(k)}$} (odot);
\draw[fl] (odot) -- (radd);
\draw[fl] (radd) -- (ln);
\draw[fl] (ln) -- (out);
\node[lbl,below=0.4mm of xatt] {$\bm{X}_A$ keys, values};
\draw[slim] (xatt.north) -- ++(0,0.62) -| node[lbl,above,pos=0.25]{$\bm{A}^{(k)}$} (odot.north);
\draw[slim] ($(st.south)+(0.18,0)$) -- ++(0,-0.62) -| (gate.south);
\draw[slim] ($(st.south)+(0.18,-0.62)$) -| (radd.south);
\draw[fl,dashed,black!55] (ln.south) -- ++(0,-1.25) -| node[lbl,below,pos=0.25]{repeat $K\!=\!3$, shared weights} ($(st.south)+(-0.30,0)$);
\node[font=\small\bfseries,anchor=west] at (-0.9,-1.9) {(b)};
\end{tikzpicture}
\end{adjustwidth}
\caption{\method{} architecture. \textbf{(a)}~Placement, drawn for Qwen2.5-VL, where the coupler receives the visual module's merged output (one row per merged patch token, $d\!=\!2048$) before the language decoder. On Gemma-4, the coupler is applied to the output of the visual embedding projection ($256$ tokens per image, $d\!=\!2560$). The coupler output is scaled by $\alpha$, initialized to zero, and added to an unmodified copy of $\bm{X}_B$, so the adapted model is exactly the pretrained model at initialization. Inputs with fewer than two images skip the coupler (dashed). \textbf{(b)}~One refinement step. The relation vector $\bm{m}$ enters only the attention query and is never accumulated into the state; the gated attention output is summed with the state \emph{inside} the layer normalization, so $\bm{X}_B^{(K)}$ is the full refined state rather than a correction term. Blue components are trained.}
\label{fig:architecture}
\end{figure}

\subsection{Architectural Requirements}
\method{} requires a strictly modular backbone (Section~\ref{sec:mllm}) as we intercept visual tokens at the vision--language interface in order to preserve 2D spatial locality. Deeply fused architectures entangle visual and linguistic tokens at every layer and would require a different interception strategy.

We select Gemma-4-E4B-it (SigLIP~\cite{zhai2023siglip} vision encoder, hidden size 2560) and Qwen2.5-VL-3B-Instruct (hidden size 2048) as targets. The two backbones expose different visual interfaces, and we do not treat their hook locations as identical: for Qwen, the adapter receives the visual module's merged output (a $[\sum_i n_i, 2048]$ token matrix, split per image using the image grid), and for Gemma, the visual embedding-projection output (a $[256N, 2560]$ matrix, split into $256$-token chunks per image).

\subsection{Recurrent Cross-View Coupler}
Given visual token embeddings from two consecutive views, $\bm{X}_A\in\mathbb{R}^{N_A\times d}$ (reference) and $\bm{X}_B\in\mathbb{R}^{N_B\times d}$ (target), the coupler proceeds as in Figure~\ref{fig:architecture}.

\subsubsection{Spatial Pooling}
A learned query anchor $\bm{q}\in\mathbb{R}^{1\times d}$ pools each frame by attending over its tokens, using standard multi-head attention~\cite{vaswani2017attention} with 4 heads:
\begin{equation}
    \bm{p}_i=\text{MHA}_{\text{pool}}(\bm{q},\bm{X}_i,\bm{X}_i),\quad i\in\{A,B\}.
\end{equation}
These pooled representations also drive the auxiliary objective (Section~\ref{sec:training}).

\subsubsection{Relation Branches}
The concatenated pooled vectors pass through two parallel MLP branches, whose outputs are concatenated into a relation vector
\begin{equation}
    \bm{m}=[\text{MLP}_1([\bm{p}_A;\bm{p}_B]);\text{MLP}_2([\bm{p}_A;\bm{p}_B])]
    \in\mathbb{R}^{1\times d}.
\end{equation}
Both branches receive the same input. Neither receives pose, depth, or correspondence supervision, and neither is constrained to represent translation or rotation.

\subsubsection{Iterative Cross-View Adaptation}
Starting from $\bm{X}_B^{(0)}=\bm{X}_B$, we apply $K$ recurrent refinement steps with weights shared across iterations:
\begin{align}
    \bm{Q}^{(k)} &= \bm{X}_B^{(k-1)}+\bm{m}\label{eq:query}\\
    \bm{A}^{(k)} &= \text{MHA}_{\text{cross}}(\bm{Q}^{(k)},\bm{X}_A,\bm{X}_A)
                    \quad\text{(8 heads)}\label{eq:attn}\\
    \bm{g}^{(k)} &= \sigma(\text{Linear}([\bm{X}_B^{(k-1)};\bm{A}^{(k)}]))\label{eq:gate}\\
    \bm{X}_B^{(k)} &= \text{LN}(\bm{X}_B^{(k-1)}+\bm{g}^{(k)}\odot\bm{A}^{(k)})\label{eq:update}.
\end{align}
Note that Equation~(\ref{eq:query}) adds $\bm{m}$ to $\bm{X}_B^{(k-1)}$ only to form the attention query used in Equation~(\ref{eq:attn}); $\bm{m}$ itself is not accumulated into the state, and the update in Equation~(\ref{eq:update}) does not contain it. The relation vector thus acts as a constant contextual signal at each refinement step. The sigmoid gate (Equation~(\ref{eq:gate})) lets the model selectively incorporate cross-view information at each iteration. We set $K\!=\!3$, and because the weights are shared, $K$ can be varied at inference without retraining (Section~\ref{sec:kdepth}).

Each iteration applies a gated residual followed by layer normalization~\cite{ba2016layernorm}, so $\bm{X}_B^{(K)}$ is the \emph{fully refined representation}: it already contains $\bm{X}_B$ through the iterative residual chain and is not a standalone correction term.

For inputs with $N>2$ images, we apply sliding-window coupling: pairs $(1,2)$, $(2,3)$, $\ldots$, are processed sequentially. Refinement is written back in place, so pair $(2,3)$ takes the already refined view 2 as its reference; view 1 passes through unmodified, and views $2,\ldots, N$ each carry one refinement.

\subsubsection{Single-Image Bypass}
The coupler operates on multi-view pairs and is therefore defined only for $N\!\ge\!2$. Inputs with fewer than two images \emph{skip it entirely}, in both training and evaluation, so single-image questions execute the pretrained visual path unchanged.

\subsection{Identity-Initialized Residual}
The coupler output is combined with the untouched target embedding as
\begin{equation}
    \widetilde{\bm{X}}_B=\bm{X}_B^{(0)}+\alpha\cdot\bm{X}_B^{(K)},
    \qquad \alpha\in\mathbb{R},\; \alpha_{\text{init}}=0 .
\end{equation}
Because $\bm{X}_B^{(K)}$ already incorporates $\bm{X}_B^{(0)}$ through the iterative residual updates, $\alpha$ controls how much of the fully refined signal is mixed with the original; the layer normalizations inside each refinement step re-center and re-scale $\bm{X}_B^{(K)}$, so the additive form does not produce a literal doubling of $\bm{X}_B^{(0)}$.

With $\alpha$ initialized to zero, the adapter is a strict identity at the start of training, protecting the frozen backbone from untrained visual tokens during early optimization. In Section~\ref{sec:gate}, a convex-gate alternative at the vision-language projection boundary is severely destructive on Gemma-4 under the same recipe.

\subsection{Training Configuration}
\label{sec:training}

\subsubsection{Frozen Components}
\label{sec:frozen}
The original backbone weights are frozen in every arm, and the coupler is the only trained component in the inference path of every reported \method{} arm. During training, a co-trained LoRA is also updated (below); Table~\ref{tab:arms} lists, for every arm, what is trained, what is active at evaluation, the learning rates and the training steps, and checkpoint identifiers for every arm are listed in the repository README. On Gemma, the LoRA modules attach to the vision and audio encoder towers rather than the decoder (they target modules named \texttt{q/k/v/o\_proj.linear}, which in Gemma-4 exist only in the encoder towers), and their $\bm{B}$ matrices remain exactly zero throughout training, confirmed in every saved checkpoint, so the effective update $\bm{B}\bm{A}$ is identically zero; the co-trained-LoRA-only arm (the Gemma \method{} checkpoint with the coupler bypassed) reproduces the pretrained model's predictions exactly on every benchmark. They stay at zero because, in a single-step gradient check of this training path, no gradient reaches the vision-tower adapters once the coupler is attached (they do receive gradient without it), so the Gemma \method{} runs are in effect coupler-only training. On Qwen, we evaluate the coupler without its co-trained LoRA.

\begin{table}[t]
\caption{Trained and evaluated components of every arm. All arms freeze the original backbone weights and use the same data and effective batch size. LR: learning rate. The repeated runs of Section~\ref{sec:target} use the same configurations with seeds 42 and 43. Checkpoint identifiers for every arm, including the repeated runs, are listed in the repository README. The matched control of Section~\ref{sec:matched} evaluates the Qwen \method{} checkpoint with its co-trained LoRA kept active. The rank-144 LoRA, coupler-only and both convex-gate arms are single runs with seed 42, as are the ablations of Section~\ref{sec:ablations} and the learning-rate and stopping-point variants of Section~\ref{sec:collapse}, which change only the stated setting.\label{tab:arms}}
\begin{adjustwidth}{-\extralength}{0cm}
\centering
\footnotesize
\setlength{\tabcolsep}{3pt}
\begin{tabular}{llllll}
\toprule
\textbf{Arm} & \textbf{Backbone} & \textbf{Trained} & \textbf{LR} & \textbf{Steps} & \textbf{Active at evaluation}\\
\midrule
LoRA & Qwen & LoRA r16, decoder q/k/v/o & $2\times10^{-5}$ & 10,000 & LoRA\\
LoRA & Gemma & LoRA r16, decoder q/k/v/o & $2\times10^{-5}$ & 40,000 & LoRA\\
LoRA, capacity-matched & Gemma & LoRA r144, decoder q/k/v/o & $2\times10^{-5}$ & 5,000 & LoRA\\
\method{} & Qwen & coupler + LoRA r16, decoder q/k/v/o & $10^{-4}$ / $2\times10^{-5}$ & 10,000 & coupler only\\
\method{} & Gemma & coupler + LoRA r16, vision/audio towers & $10^{-4}$ / $2\times10^{-5}$ & 40,000 & coupler (LoRA inert)\\
\method{}, coupler only & Qwen & coupler & $10^{-4}$ & 10,000 & coupler\\
Convex gate & Gemma & as \method{}, convex mixing & $10^{-4}$ / $2\times10^{-5}$ & 40,000 & gated coupler (LoRA inert)\\
Convex gate, identity init. & Gemma & as convex gate, $\bm{g}\approx0$ at init. & $10^{-4}$ / $2\times10^{-5}$ & 40,000 & gated coupler (LoRA inert)\\
\bottomrule
\end{tabular}
\end{adjustwidth}
\end{table}

A rank-16 LoRA is co-trained alongside the coupler in both runs, at the base learning rate, with the coupler's group at five times it. On Qwen, it targets the decoder attention projections, so the coupler is optimized alongside a changing decoder adapter, which is discarded at inference, so no trained weight acts on the decoder in any reported \method{} arm outside the matched control of Section~\ref{sec:matched}; on Gemma, it never leaves zero. We report checkpoints at 10,000 training steps on Qwen and 40,000 on Gemma (one sample per step; Section~\ref{sec:reporting} describes how they were chosen). Training takes about $1.2$\,s per step on Qwen and $0.8$\,s on Gemma on a single RTX 3090, about $3.3$ GPU-hours for a Qwen run and $9$ for a Gemma run. To measure run-to-run variation, we retrained the \method{} arm on both backbones, and the Gemma LoRA arm up to 5,000 steps, with seeds 42 and 43 under the same recipe; the original runs used no fixed seed. The repeated Gemma LoRA runs use the original 40,000-step schedule and are stopped at 5,000 steps, matching the original 5,000-step checkpoint of Section~\ref{sec:collapse}. Seeds change parameter initialization and dropout; the data stream order is fixed. Each repeated run is evaluated only at the reported step, with no further checkpoint selection.

\subsubsection{Parameter Counts}
Coupler: 81.96M ($d\!=\!2560$, Gemma) and 52.46M ($d\!=\!2048$, Qwen). LoRA scales with depth and hidden size; 7.37M on Qwen and 9.08M on Gemma. The coupler therefore has about seven to nine times the trainable capacity of the LoRA baseline, and the comparison is not at a matched parameter budget; Section~\ref{sec:collapse} reports a capacity-matched LoRA.

\subsubsection{Training Data}
We use the SAT-v2 multi-image spatial question-answering corpus~\cite{ray2025sat}, streamed from HuggingFace. Rows with fewer than two images are skipped since the coupler requires cross-frame context, and inputs are capped at their first four images during training for memory safety; no cap is applied during inference. In this corpus, every multi-image row has exactly two images, so the cap never binds during training. We stream the corpus directly in its stored order without shuffling; a cached reconstruction (dataset revision \texttt{77d83da}) contains 172,384 rows, of which 20,660 are multi-image eligible. A training step processes one eligible sample, with an optimizer update every four steps (effective batch 4), so the 10,000-step Qwen runs see about half of the eligible rows, and the 40,000-step Gemma runs about $1.9$ passes over them. We therefore report training steps and eligible rows rather than a single sample count.

\subsubsection{Optimization and Objective}
AdamW~\cite{loshchilov2019adamw} at $2\times10^{-5}$ for LoRA parameters and $10^{-4}$ for the coupler; weight decay 0.01, a cosine learning-rate schedule, preceded in the coupler arms by a linear warmup over the first 10,000 training steps (2,500 optimizer updates of a schedule defined over 50,000 updates), so the reported coupler checkpoints are taken at the peak learning rate on Qwen and at $94\%$ of it on Gemma; an effective batch size of 4, gradient clipping at 1.0, 4-bit NF4 with bfloat16 compute~\cite{dettmers2023qlora}, single RTX 3090. Step counts throughout, including Table~\ref{tab:arms}, are training steps of one sample each; the optimizer and the learning-rate schedule advance once per optimizer update, every four training steps. The total loss adds an auxiliary term at temperature $0.1$ on the pooled frame representations, $\mathcal{L}=\mathcal{L}_{\text{LM}}+0.1\cdot\mathcal{L}_{\text{pair}}$. Negatives are the other adjacent pairs drawn from the same sliding window, so with the four-image training cap, the contrastive set holds at most three candidates; with a single adjacent pair, there are no negatives, and a separate cosine term is used instead. With $P=N-1$ adjacent pairs, $\bm{a}_i$ and $\bm{b}_i$ the $\ell_2$-normalized pooled vectors $\bm{p}_A$ and $\bm{p}_B$ of pair $i$, and $S_{ij}=\bm{a}_i^{\top}\bm{b}_j/\tau$ with $\tau=0.1$, the objective is
\begin{equation}
\mathcal{L}_{\text{pair}}=
\begin{cases}
\tfrac{1}{2}\big[\mathrm{CE}(S,I)+\mathrm{CE}(S^{\top},I)\big], & P\ge2,\\
1-\bm{a}_1^{\top}\bm{b}_1, & P=1,
\end{cases}
\end{equation}
where $\mathrm{CE}(S,I)$ is the row-wise cross-entropy with each pair's own partner as the positive, a symmetric InfoNCE~\cite{oord2018representation} for $P\ge2$. Every multi-image training input in SAT-v2 has exactly two images (Section~\ref{sec:training}), so only the cosine branch is active during training. It acts as a soft regularizer on the pooler rather than large-scale contrastive learning. Quantization applies to training only: all evaluations and overhead measurements use the unquantized backbone in bfloat16.

\subsection{Experimental Conditions}
We evaluate both backbones under three conditions:
\begin{enumerate}
    \item \textbf{Base}: the pretrained instruction model.
    \item \textbf{LoRA}: rank-16 LoRA trained on the same spatial data, no coupler.
    \item \textbf{\method{}}: the coupler trained over a frozen backbone.
\end{enumerate}
Conditions 2 and 3 are separately trained recipes. They differ in architecture and optimization, so a difference between them compares recipes and does not, by itself, isolate the coupler. To bound the coupler's own inference-time contribution, we additionally evaluate the trained checkpoint with the module bypassed, holding every weight and the decoding path fixed (Section~\ref{sec:matched}).

All conditions within a backbone share benchmark files, prompts, processor settings, deterministic decoding, and evaluator code. We use each benchmark's default VLMEvalKit prompt, with no custom prompt, and each processor's default image resolution settings, except that every Gemma-4 arm resizes input images to $448\times448$ (256 visual tokens per image). Decoding is greedy and capped at 32 new tokens for multiple-choice items on Gemma and at the evaluator default of 2,048 on Qwen. Answers are parsed with the evaluator's rule-based matching (exact matching on BLINK and option extraction on the other benchmarks), without an LLM judge. The exact evaluator source used, including the coupler hooks, is pinned in the released repository (Data Availability Statement). Training and evaluation use PyTorch 2.7.1, Transformers 5.12.0, PEFT 0.19.1, and bitsandbytes 0.49.2. Predictions are joined by item identifier, never by row position, and parser failures count as incorrect.

\subsection{Benchmarks and Populations}
We evaluate on BLINK ($n\!=\!1{,}901$, 14 categories)~\cite{fu2024blink}, MMSI-Bench ($n\!=\!1{,}000$, 11 categories)~\cite{yang2026mmsi}, MindCube ($n\!=\!1{,}040$, the \texttt{tiny} split)~\cite{wang2026mindcube}, EmbSpatialBench ($n\!=\!3{,}640$)~\cite{du2024embspatial}, and ViewSpatialBench ($n\!=\!5{,}712$)~\cite{li2025viewspatial} under the EASI evaluator~\cite{li2025easi}.

Within BLINK, we predeclare three populations: Multi-view Reasoning as the target ($n\!=\!133$), six single-image categories as a retention control ($n\!=\!793$), and the seven remaining multi-image categories as a non-target control ($n\!=\!975$). The coupler executes on the first and third and is bypassed on the second.

\subsection{Reporting}
\label{sec:reporting}
Every arm answers the same questions, so we compare them item by item rather than only in aggregate. We report the accuracy difference, a 100,000-replicate paired bootstrap 95\% interval (resampling seed 20260722), and \emph{discordant} wins and losses, the items on which the two arms disagree. Discordant counts separate a two-point change arising from nine wins and six losses, from one arising from three wins and no losses. Per-category differences are reported descriptively. Where we report a $p$-value it is an exact McNemar test, the two-sided binomial test on the discordant pairs, uncorrected for multiple comparisons. Checkpoints were chosen after evaluating a small number of saved checkpoints per backbone (Gemma at 20k, 40k and 45k steps; Qwen at 10k and 20k) on the evaluation benchmarks, and the stored diagnostic histories come from the training split rather than a held-out split, so the selection is benchmark-informed. The LoRA arms are reported at the same step count as \method{} on each backbone, and the repeated runs are evaluated only at that step. For repeated runs, we report the mean $\pm$ standard deviation of the per-run differences across runs and a one-sample $t$-test of those differences against zero (2 degrees of freedom for three runs). Items are treated as independent, so where benchmark questions share a scene, the intervals may be optimistic; the intervals are therefore descriptive summaries of item-level variation, and we do not use them as confirmatory tests. MindCube identifies the scene of each item; resampling its 123 scenes instead of items leaves every conclusion unchanged, with \method{} minus LoRA at $[+2.07,+5.89]$ on Qwen and $[+7.58,+13.35]$ on Gemma, against $[+2.12,+5.77]$ and $[+7.31,+13.65]$ item by item.

\pgfplotstableread[col sep=comma,header=true]{
label,delta
Pos-Cam-Cam,-10.75
Func.\ Corresp.,-7.69
Attr-Meas,-6.25
Motion-Obj,-2.63
Pos-Obj-Reg,-1.18
Forensic Det.,1.52
IQ Test$^\dagger$,2.67
Sem.\ Corresp.,2.88
Pos-Cam-Obj,3.49
Pos-Cam-Reg,3.61
Pos-Reg-Reg,3.70
MSR,4.04
Counting$^\dagger$,4.17
Attr-Appr,6.06
Pos-Obj-Obj,6.38
Motion-Cam,6.76
Object Loc.$^\dagger$,7.38
Multi-view Reas.,8.27
Rel.\ Reflectance$^\dagger$,9.70
Spatial Relation$^\dagger$,11.89
Vis.\ Corresp.,13.95
Jigsaw,15.33
Visual Similarity,15.56
Relative Depth$^\dagger$,16.94
Art Style,25.64
}\catdata

\section{Results}

\subsection{Negative Transfer under LoRA}
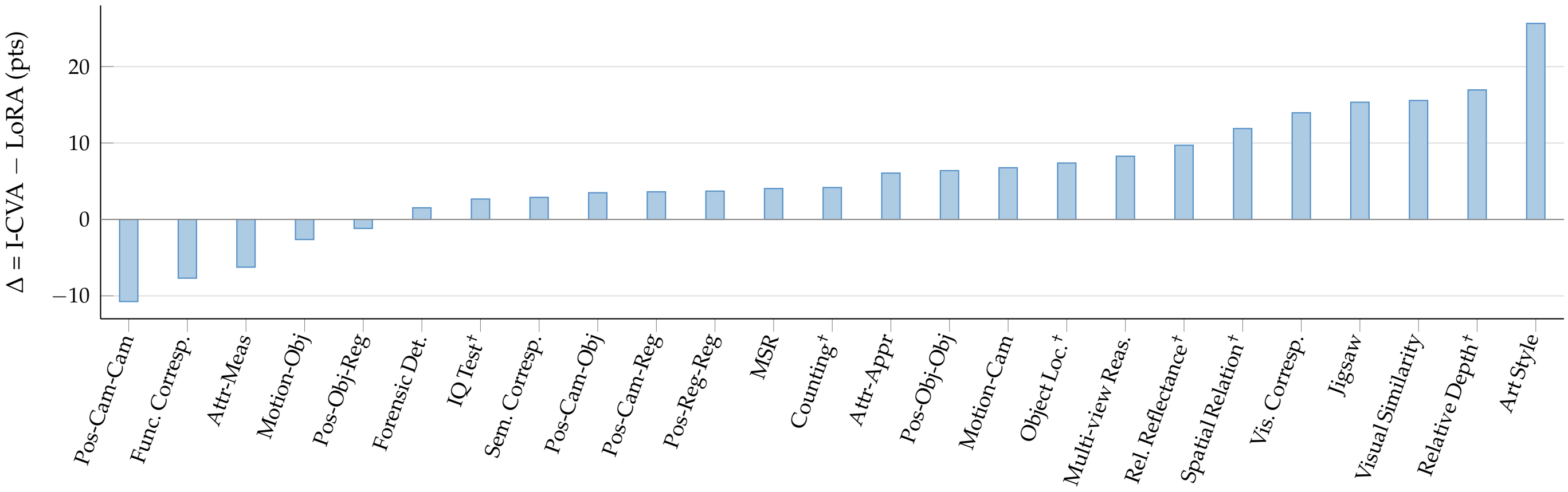
\begin{figure}[t]
\begin{adjustwidth}{-\extralength}{0cm}
\centering
\begin{tikzpicture}
\begin{axis}[
  width=\linewidth, height=5.2cm,
  ybar, bar width=6pt,
  ymin=-13, ymax=28,
  ylabel={\footnotesize $\Delta$ = \method{} $-$ LoRA (pts)},
  ylabel near ticks,
  xtick=data,
  xticklabels from table={\catdata}{label},
  x tick label style={rotate=70,anchor=east,font=\scriptsize,inner sep=1pt},
  y tick label style={font=\scriptsize},
  ymajorgrids, grid style={black!12},
  axis x line*=bottom, axis y line*=left,
  enlarge x limits=0.02,
  clip=false,
]
\addplot[draw=icvablue!85,fill=icvablue!40] table[x expr=\coordindex,y=delta]{\catdata};
\draw[black!45,thin] ({rel axis cs:0,0}|-{axis cs:0,0}) -- ({rel axis cs:1,0}|-{axis cs:0,0});
\end{axis}
\end{tikzpicture}
\end{adjustwidth}
\caption{Per-category difference, \method{} minus independently trained LoRA, on Gemma-4 across all 25 BLINK and MMSI-Bench categories. $\dagger$ marks the six single-image categories on which the coupler is bypassed; there the difference measures LoRA's damage against an unmodified model. Over the 19 categories on which the coupler executes, \method{} is higher on 14.}
\label{fig:catdiff}
\end{figure}

On Gemma-4, LoRA fine-tuning on multi-image spatial data is severely damaging. BLINK falls $9.26$ points (95\% CI $[-11.47,-7.00]$; 154 wins against 330 losses), EmbSpatialBench $10.41$ and MindCube $10.67$. Of the 24 BLINK and MMSI categories that move, 20 move against the pretrained model. Figure~\ref{fig:catdiff} contrasts \method{} with the LoRA arm on every category.

\subsubsection{Collapse on the Target Capability}
\label{sec:collapse}
The degradation also reaches the training objective. Trained exclusively on multi-image spatial question answering, LoRA reduces BLINK Multi-view Reasoning from $50.38$ to $44.36$ and MMSI camera-motion tracking from $17.57$ to $13.51$.

Table~\ref{tab:collapse} shows the prediction distribution behind the first of these. Every Multi-view Reasoning question asks whether the camera moved clockwise (option A) or counter-clockwise (option B); the ground truth is A for 59 of the 133 questions and B for the remaining 74. The LoRA model selects A on all 133, emitting the string \texttt{left} on 109 of them and \texttt{A} on the other 24; Figure~\ref{fig:qualitative} shows one such item. Its accuracy of $44.36$ therefore equals $59/133$, the score obtained by a predictor that ignores the images. The pretrained model and \method{} both vary their answers across items, and the LoRA model returns the same answer on every item in this category. When every image is replaced by the same uniform gray image, the LoRA model still answers A on all 133 questions, both at 40,000 steps and at 5,000, whereas the pretrained model changes its answer on 36 of them and, without visual input, also answers A on all 133; the collapsed model's answers in this category therefore do not depend on the images.

\begin{figure}[t]
\centering
\begin{tabular}{@{}c@{\hspace{2mm}}c@{}}
\includegraphics[width=0.30\linewidth]{fig/qual/mvr_113_1.jpg} &
\includegraphics[width=0.30\linewidth]{fig/qual/mvr_113_2.jpg}\\[0.3mm]
{\footnotesize frame 1} & {\footnotesize frame 2}
\end{tabular}

\vspace{2mm}
\begin{minipage}[c]{0.55\linewidth}
{\small\itshape ``The images are frames from a video shooting a static
scene. The camera is either moving clockwise (left) or counter-clockwise
(right). Is the camera moving left or right?''}
\end{minipage}\hfill
\begin{minipage}[c]{0.38\linewidth}
\centering\small
\begin{tabular}{@{}l@{\hspace{3mm}}l@{\hspace{3mm}}l@{}}
\toprule
Condition & Ans. & \\
\midrule
Ground truth & \texttt{B} & \\
Base         & \texttt{A} & \xmark\\
LoRA         & \texttt{left} & \xmark\\
\method{}    & \texttt{B} & \cmark\\
\bottomrule
\end{tabular}
\end{minipage}
\caption{A Multi-view Reasoning item on Gemma-4. Answering requires relating the two frames to infer the direction of camera travel. The LoRA model emits the bare string \texttt{left} here and on 108 further items, selecting option A on all 133 questions in this category (Table~\ref{tab:collapse}). \method{} answers this item correctly.}
\label{fig:qualitative}
\end{figure}

\begin{table}[t]
\caption{Prediction distribution on the 133 BLINK Multi-view Reasoning questions (Gemma-4). Ground truth is A for 59 questions and B for 74, so a constant-A predictor scores $44.36$. Bold marks the degenerate distribution.\label{tab:collapse}}
\centering
\begin{tabular}{lrrr}
\toprule
\textbf{Condition} & \textbf{Selects A} & \textbf{Selects B} & \textbf{Accuracy}\\
\midrule
Base            & 97  & 36 & 50.38\\
LoRA            & \textbf{133} & \textbf{0}  & 44.36\\
\method{}       & 90  & 43 & 52.63\\
\bottomrule
\end{tabular}
\end{table}

The collapse is not an artifact of training length: at 5,000 steps, one eighth of the reported run, the Gemma-4 LoRA arm already selects A on all 133 questions and scores $44.36$, with BLINK at $45.34$. Nor is it avoided by an earlier stopping point or a more conservative learning rate (seed 42): at the same learning rate, the LoRA arm answers A on 130 of 133 questions after 1,000 steps and on all 133 after 2,500, losing $2.89$ and $4.42$ BLINK points; at a learning rate four times lower ($5\times10^{-6}$), it answers A on 115 after 2,500 steps, 132 after 5,000 and all 133 after 10,000, losing $2.74$, $4.94$ and $5.37$ points. Every checkpoint in this sweep loses BLINK accuracy, so selecting among them on held-out data would not avoid the loss. At the same lower base learning rate (coupler $2.5\times10^{-5}$), \method{} (seed 42, 40,000 steps) retains the pretrained model: BLINK moves $-0.32$ ($[-0.89,+0.26]$), MMSI-Bench $+0.20$ and MindCube $0.00$, and it continues to vary its Multi-view Reasoning answers (96 A, 37 B). Additional capacity does not avoid the collapse: a LoRA of rank 144 (about 82M trainable parameters, matching the coupler, at the same $\alpha/r$), trained identically with seed 42, also answers A on all 133 questions at 5,000 steps and loses $9.26$ BLINK points, against $6.47$ for rank 16 with the same seed. On Qwen2.5-VL, the damage is narrower but not absent. BLINK moves $+0.21$ points, EmbSpatialBench moves $+0.08$ and ViewSpatialBench is unchanged, but MMSI moves $-1.00$ and MindCube $-4.33$ (22 wins against 67 losses). The two LoRA arms use identical data, rank, learning rate, and schedule, so the severity of negative transfer is backbone- and benchmark-dependent under a fixed adaptation recipe. We therefore include a no-transfer baseline.

\subsubsection{External Comparison}
\label{sec:external}
Recently published spatial systems show the same negative transfer. Table~\ref{tab:external} reports two published Qwen2.5-VL-3B spatial systems against that base under a common evaluator. Both lose accuracy on benchmarks they did not target, one of them heavily, while \method{} holds every non-target benchmark within $0.7$ points of the pretrained model.

\begin{table}[t]
\caption{Published Qwen2.5-VL-3B spatial systems on the EASI leaderboard~\cite{li2025easi}. All three adapt that base; each column is the difference against it, under the leaderboard's configuration for the first two rows and ours for \method{}. Only within-row differences are meaningful; bold marks the largest losses.\label{tab:external}}
\centering
\begin{tabular}{lrrr}
\toprule
\textbf{System} & \textbf{BLINK} & \textbf{MMSI} & \textbf{MindCube}\\
\midrule
SenseNova-SI-1.1   & $-3.05$ & $+2.20$ & $+15.00$\\
MindCube RawQA-SFT & $\bm{-13.57}$ & $\bm{-26.90}$ & $+14.13$\\
\method{} (ours)   & $-0.26$ & $+0.70$ & $-0.38$\\
\bottomrule
\end{tabular}
\end{table}

\subsection{Negative Transfer under a Convex Gate}
\label{sec:gate}
We trained the same coupler on Gemma-4 at the same interception point with a learned convex gate, $\tilde{\bm{X}}_B=(1-\bm{g})\odot\bm{X}_B+\bm{g}\odot\bm{X}_B^{(K)}$ with $\bm{g}=\sigma(\mathrm{Linear}([\bm{X}_B;\bm{X}_B^{(K)}]))$, the standard highway form~\cite{srivastava2015highway}. The sigmoid forces the two mixing weights to be non-negative and to sum to one, so the output is a convex combination of the pretrained and the refined representation, with nothing pinning it to the pretrained side at initialization. Coupler, data, rank, learning rates, auxiliary loss, schedule, and step count are otherwise identical to the \method{} recipe (seed 42, Table~\ref{tab:arms}), and its co-trained LoRA likewise remains at zero (Section~\ref{sec:frozen}), so the two arms differ only in how the coupler's output is admitted. All three conditions are evaluated under a common evaluator configuration.

The gate costs $7.05$ points on BLINK (95\% CI $[-8.89,-5.21]$; 99 wins against 233 losses, $p=1.4\times10^{-13}$) and $7.79$ on MindCube ($[-10.58,-5.00]$, $p=5.3\times10^{-8}$); MMSI-Bench moves $+2.00$ with an interval spanning zero. Table~\ref{tab:gate} shows the damage per category.

\begin{table}[t]
\caption{BLINK accuracy (\%) on Gemma-4 under a learned convex gate. Categories are grouped by whether the coupler executes on them. The six bypassed categories ($n\!=\!793$) are omitted: all arms emit identical predictions on every one. Gate (id.): the convex gate initialized at the pretrained path. \method{} (orig.): the original run; \method{} (s42): the seed-42 run, matched in seed to both gate arms.\label{tab:gate}}
\centering
\setlength{\tabcolsep}{4pt}
\begin{tabular}{lrrrrr}
\toprule
\textbf{Category (coupler executes)} & \textbf{Base} & \textbf{Gate} & \textbf{Gate (id.)} & \textbf{\method{} (orig.)} & \textbf{\method{} (s42)}\\
\midrule
Multi-view Reasoning    & 50.38 & 45.86 & 54.89 & 52.63 & 50.38\\
Forensic Detection      & 25.76 & 25.00 & 25.00 & 26.52 & 25.76\\
Functional Correspondence & 17.69 & 20.00 & 16.15 & 16.15 & 20.77\\
Semantic Correspondence & 30.94 & 25.90 & 31.65 & 31.65 & 32.37\\
Art Style               & 60.68 & 47.01 & 45.30 & 61.54 & 61.54\\
Jigsaw                  & 67.33 & 54.00 & 55.33 & 68.00 & 69.33\\
Visual Similarity       & 65.93 & 48.15 & 46.67 & 62.96 & 67.41\\
Visual Correspondence   & 61.63 & 25.00 & 29.07 & 59.88 & 59.88\\
\bottomrule
\end{tabular}
\end{table}

The gate moves Multi-view Reasoning by $-4.51$ points, Forensic Detection by $-0.76$ and Functional Correspondence by $+2.31$. On Multi-view Reasoning, it answers \texttt{A} on $129$ of $133$ questions, where the pretrained model uses both options ($97/36$), and scores close to a constant-A predictor ($45.86$ against $44.36$). It pays in appearance fidelity: Visual Correspondence falls $36.63$ points, Visual Similarity $17.78$, Art Style $13.67$ and Jigsaw $13.33$, all determined by matching surface appearance across views, against a largest loss of $1.74$ for the seed-matched \method{} run on the same set ($2.96$ for the original run). The failure mode is the one LoRA exhibits: on Visual Correspondence, the gate answers \texttt{B} on $130$ of $172$ questions, where the pretrained model spreads across all four options, so the collapse of Section~\ref{sec:collapse} is not specific to updating decoder weights. The damage is confined to the execution set: on the six bypassed categories ($n\!=\!793$) the pretrained model, the gate and both \method{} runs return identical accuracy in every case.

Two mixing rules over the same coupler, therefore, behave very differently. The convex gate shifts toward a single option in every category where it executes, answering one option on more than $90\%$ of questions in five of them, which is the failure mode LoRA exhibits on the decoder, reproduced here with no decoder weights trained. The identity-initialized residual does not exhibit this; the worst category of the seed-matched run loses $1.74$ ($2.96$ in the original run) against the gate's $36.63$. The gate's trajectory shows how the adapted path comes to dominate: measured on the 574 two-image BLINK items, its mean value, the weight on the refined path, rises from $0.50$ at initialization to $0.77$ at 5,000 steps and $0.91$ at 40,000, exceeding $0.5$ on $98\%$ of gate values, and the final checkpoint changes the visual tokens by $178\%$ of their norm, against $11\%$ for the seed-42 \method{} run. The module and its capacity are identical; the two arms differ only in how the coupler's output is admitted. Under this recipe, the convex gate moved onto the adapted path, while the residual's learned scale remained small in these runs, at $0.0625$ in both the original and the seed-42 Gemma run (Section~\ref{sec:scale}).

Initializing the gate at the pretrained path did not prevent the collapse of appearance matching. With its weights zeroed and its bias set so that $\bm{g}\approx0.0025$ at the start of training, the output begins as the pretrained representation. The same arm (seed 42) still loses $6.00$ BLINK points ($[-7.84,-4.16]$; 104/218, $p=2.0\times10^{-10}$) and $8.27$ on MindCube ($[-10.96,-5.58]$, $p=4.6\times10^{-9}$), with MMSI-Bench at $+1.20$ and an interval spanning zero. Appearance-matching categories fall by $12$ to $33$ points while Multi-view Reasoning rises to $54.89$ (Table~\ref{tab:gate}). The gate leaves the pretrained side during training, reaching a mean of $0.26$ at 5,000 steps and $0.77$ at 40,000, by which point it changes the visual tokens by $153\%$ of their norm. Starting near the pretrained path therefore did not prevent the collapse under the convex parameterization. We read this as a difference between the two tested parameterizations under this recipe and optimization, not as a general property of either mixing rule: both gate variants moved far from the pretrained path during training, whereas the residual's scale remained small; because that scale is stored in bfloat16, part of its stability may reflect rounding rather than optimization (Section~\ref{sec:scale}).

\subsection{Target and Retention Populations}
\label{sec:target}
Table~\ref{tab:target} reports \method{} against the pretrained model on the three predeclared BLINK populations. The net movement is the same on both backbones, though the underlying behavior differs: on Qwen, it consists of three wins and no losses; on Gemma, nine wins against six losses.

\begin{table}[t]
\caption{\method{} minus base on the predeclared BLINK populations. The coupler executes on the target and non-target populations and is bypassed on the retention population.\label{tab:target}}
\centering
\begin{tabular}{llrrrr}
\toprule
\textbf{Backbone} & \textbf{Population} & $\bm{n}$ & $\bm{\Delta}$ & \textbf{95\% CI} & \textbf{W/L}\\
\midrule
\multirow{3}{*}{Qwen2.5-VL}
 & Multi-view Reasoning & 133  & $+2.26$ & $[\phantom{-}0.00,+5.26]$ & 3/0\\
 & Single-image (bypassed) & 793 & $0.00$ & --- & 0/0\\
 & Multi-image non-target & 975 & $-0.82$ & $[-2.15,+0.51]$ & 19/27\\
\midrule
\multirow{3}{*}{Gemma-4}
 & Multi-view Reasoning & 133  & $+2.26$ & $[-3.76,+8.27]$ & 9/6\\
 & Single-image (bypassed) & 793 & $0.00$ & --- & 0/0\\
 & Multi-image non-target & 975 & $-0.51$ & $[-1.85,+0.72]$ & 18/23\\
\bottomrule
\end{tabular}
\end{table}

The effect corresponds to three additional correct answers on Qwen and a net of three on Gemma. The Gemma interval is $[-3.76,+8.27]$ and the Qwen lower bound lies at zero, so we report the direction along with discordant counts. The exact McNemar tests give $p=0.25$ (Qwen, 3/0) and $p=0.61$ (Gemma, 9/6). These movements do not establish a reliable improvement. Retention, where the learned path actually executes, is measured by the non-target multi-image population ($-0.82$ and $-0.51$, intervals spanning zero); an interval spanning zero does not establish equivalence, and we specify no non-inferiority margin.

\textbf{Repeated training.} Table~\ref{tab:seeds} repeats these comparisons over three training runs per backbone (the original run and seeds 42 and 43, Section~\ref{sec:frozen}). The changes remain small in every run: no run differs significantly from the pretrained model on any benchmark (exact McNemar, all $p\ge0.22$), and for no benchmark total does the mean change over the three runs differ significantly from zero (one-sample $t$-test, all $p>0.10$). The one-sample test does not compare the runs with one another, and neither test establishes equivalence; outside the target category, the largest change among the aggregates of Table~\ref{tab:seeds} in any run is $+0.92$ points, on the Gemma non-target population (seed 42). On Qwen, Multi-view Reasoning improves by a small margin in every run ($+1.50\pm0.75$ points, about two questions; $p=0.07$, one-sample $t$-test). On Gemma, the target effect is not consistent across runs ($+0.75\pm1.30$): the two new seeds leave it unchanged, with six wins and six losses each. The Gemma LoRA collapse replicates in both new seeds: at 5,000 steps, every run answers A on all 133 Multi-view Reasoning questions, and BLINK falls by $6.10$, $6.47$, and $7.15$ points.

\begin{table}[t]
\caption{Repeated training: \method{} minus base, points, for the original run and two additional seeds. Mean $\pm$ SD across the three runs; $p$ from a one-sample $t$-test of the mean change against zero, which does not compare the runs with one another. MVR: BLINK Multi-view Reasoning (target), with discordant wins/losses. Non-target: the seven other multi-image BLINK categories. EmbSpatialBench is entirely single-image, so \method{} matches the base model there by construction; ViewSpatialBench was not re-evaluated for the additional seeds.\label{tab:seeds}}
\begin{adjustwidth}{-\extralength}{0cm}
\centering
\footnotesize
\setlength{\tabcolsep}{3pt}
\begin{tabular}{llccccc}
\toprule
\textbf{Backbone} & \textbf{Run} & \textbf{BLINK} & \textbf{MVR (W/L)} & \textbf{Non-target} & \textbf{MMSI} & \textbf{MindCube}\\
\midrule
Qwen2.5-VL-3B & original & $-0.26$ & $+2.26$ (3/0) & $-0.82$ & $+0.70$ & $-0.38$\\
 & seed 42 & $-0.05$ & $+0.75$ (2/1) & $-0.21$ & $+0.10$ & $-0.10$\\
 & seed 43 & $-0.05$ & $+1.50$ (3/1) & $-0.31$ & $+0.10$ & $-0.48$\\
 & mean$\pm$SD ($p$) & $-0.12\pm0.12$ (0.22) & $+1.50\pm0.75$ (0.07) & $-0.44\pm0.33$ (0.14) & $+0.30\pm0.35$ (0.27) & $-0.32\pm0.20$ (0.11)\\
\midrule
Gemma-4-E4B-it & original & $-0.11$ & $+2.26$ (9/6) & $-0.51$ & $+0.20$ & $-0.19$\\
 & seed 42 & $+0.47$ & $0.00$ (6/6) & $+0.92$ & $-0.30$ & $-0.29$\\
 & seed 43 & $+0.37$ & $0.00$ (6/6) & $+0.72$ & $-0.10$ & $-0.67$\\
 & mean$\pm$SD ($p$) & $+0.25\pm0.31$ (0.30) & $+0.75\pm1.30$ (0.42) & $+0.38\pm0.78$ (0.49) & $-0.07\pm0.25$ (0.69) & $-0.38\pm0.25$ (0.12)\\
\midrule
Gemma LoRA (5k) & orig./42/43 & $-6.10$ / $-6.47$ / $-7.15$ & all 133 answered A & & & \\
\bottomrule
\end{tabular}
\end{adjustwidth}
\end{table}

\method{} and the pretrained model produce identical predictions on all 793 single-image questions on both backbones. This follows from the $N\!<\!2$ bypass and holds regardless of how long the coupler trains; it does not test the learned path. EmbSpatialBench provides an independent check of the same property: every one of its 3,640 questions is single-image, and \method{} reproduces the pretrained model exactly on all of them across both backbones, with zero discordant items.

\subsection{Avoided Damage on the Second Backbone}
On MindCube, \method{} is $3.94$ points above LoRA (95\% CI $[+2.12,+5.77]$, 68 wins against 27 losses), reaching $41.44$ against base's $41.83$ while LoRA falls to $37.50$. On EmbSpatialBench and ViewSpatialBench, where LoRA does no damage, the two approaches are indistinguishable ($-0.08$ and $-0.05$, both intervals spanning zero).

\begin{table}[t]
\caption{Overall accuracy (\%). Both backbones are evaluated on the same five benchmarks, all arms at matched processor settings.\label{tab:overall}}
\centering
\begin{tabular}{lccc}
\toprule
\textbf{Benchmark} & \textbf{Base} & \textbf{LoRA} & \textbf{\method{}}\\
\midrule
\multicolumn{4}{l}{\textit{Gemma-4-E4B-it}}\\
BLINK            & 51.45 & 42.19 & 51.34\\
MMSI-Bench       & 25.00 & 23.70 & 25.20\\
MindCube         & 38.94 & 28.27 & 38.75\\
EmbSpatialBench  & 61.87 & 51.46 & 61.87\\
ViewSpatialBench & 31.85 & 30.15 & 31.79\\
\midrule
\multicolumn{4}{l}{\textit{Qwen2.5-VL-3B}}\\
BLINK            & 48.66 & 48.87 & 48.40\\
MMSI-Bench       & 28.10 & 27.10 & 28.80\\
MindCube         & 41.83 & 37.50 & 41.44\\
EmbSpatialBench  & 63.93 & 64.01 & 63.93\\
ViewSpatialBench & 35.89 & 35.89 & 35.84\\
\bottomrule
\end{tabular}
\end{table}

\subsection{Stability and Overhead}
\label{sec:stability}
The non-target multi-image population moves slightly against \method{}, $-0.82$ on Qwen and $-0.51$ on Gemma, with intervals spanning zero. MindCube moves by four net items on Qwen ($-0.38$) and two on Gemma ($-0.19$), and ViewSpatialBench $-0.05$ on Qwen over 5,712 questions, of which 4,607 are single-image and bypass the module; the coupler executes on 1,105 items carrying sequences of up to 32 images, or 31 chained refinements. Individual categories move further in the original run: Jigsaw falls $5.33$ points on Qwen and MMSI camera-motion tracking $1.35$. On the 1,105 executing ViewSpatialBench items, the changes stay small at every sequence length, including lengths far beyond the two-image inputs seen in training (Table~\ref{tab:vsblen}): \method{} stays within $1.3$ points of the pretrained model in every length bin on both backbones, while the Gemma LoRA arm loses $3.0$ to $4.7$ points in every bin.

\begin{table}[t]
\caption{ViewSpatialBench items on which the coupler executes, by number of images: base accuracy (\%), and \method{} and LoRA minus base, points (discordant wins/losses for \method{}).\label{tab:vsblen}}
\centering
\small
\begin{tabular}{lrrrrrrr}
\toprule
 & & \multicolumn{3}{c}{\textbf{Qwen2.5-VL-3B}} & \multicolumn{3}{c}{\textbf{Gemma-4-E4B-it}}\\
\cmidrule(lr){3-5}\cmidrule(lr){6-8}
\textbf{Images} & $\bm{n}$ & \textbf{Base} & \textbf{\method{}} & \textbf{LoRA} & \textbf{Base} & \textbf{\method{}} & \textbf{LoRA}\\
\midrule
2--4   & 192  & 23.4 & $0.00$ (0/0)  & $+2.08$ & 26.0 & $-0.52$ (2/3) & $-4.17$\\
5--8   & 233  & 27.5 & $-1.29$ (0/3) & $+0.86$ & 20.6 & $+1.29$ (5/2) & $-3.86$\\
9--16  & 380  & 26.6 & $0.00$ (2/2)  & $-0.26$ & 24.5 & $-0.53$ (6/8) & $-4.74$\\
17--32 & 300  & 26.3 & $0.00$ (1/1)  & $-1.00$ & 22.3 & $-1.00$ (1/4) & $-3.00$\\
\midrule
All    & 1,105 & 26.2 & $-0.27$ (3/6) & $+0.18$ & 23.3 & $-0.27$ (14/17) & $-3.98$\\
\bottomrule
\end{tabular}
\end{table}

Peak inference memory on Gemma-4 rises $1.1\%$, from $14.95$\,GB to $15.11$\,GB.

Wall-clock overhead is small and linear in the number of refinements. On Qwen2.5-VL-3B (single RTX 3090, bfloat16, generation capped at 5 new tokens so the measurement isolates vision encoding and prefill, the only stage on which the coupler executes), we load one model and toggle the coupler between passes, so both arms share weights, decoding path, and thermal state; each sequence length gets 25 paired repetitions with the arm order alternating. Enabling the coupler costs $2.9\%$ at 16 images, 15 refinements ($45.3\pm13.9$\,ms against a $1{,}555$\,ms baseline), and $2.5\%$ at 32 images, or 31 chained refinements ($74.4\pm30.8$\,ms against $2{,}982$\,ms). At two and four images, the paired difference ($+3.8\pm3.8$ and $+4.4\pm3.6$\,ms) is not resolved from zero. Where it is resolved, the cost is $2.4$--$3.0$\,ms per adjacent-pair refinement, so chaining does not compound. Peak inference memory rises $0.098$\,GB at every sequence length, from $7.11$ to $7.20$\,GB at two images and $8.68$ to $8.77$\,GB at 32; this is exactly the coupler's $52.46$M bfloat16 parameters, so the refinement activations add nothing measurable. The coupler is $1.40\%$ of the backbone's $3.75$B parameters.

\subsection{Matched Adapter-Path Control}
\label{sec:matched}
We measure the adapter's inference-time contribution directly. We evaluate the checkpoint used in Table~\ref{tab:overall} with the coupler enabled and bypassed, holding all weights and decoding fixed; on Qwen, its co-trained LoRA is kept active. On a pooled multi-view population formed from BLINK Multi-view Reasoning and all of MMSI-Bench ($n\!=\!1{,}133$), enabling the coupler changes accuracy by $+0.44$ points on both backbones, with intervals spanning zero ($[-0.71,+1.59]$ and $[-0.35,+1.32]$). Across MindCube, EmbSpatialBench and ViewSpatialBench, the matched effect on Gemma is $-0.19$, $0.00$, and $-0.06$.

The bound is a Qwen result: there the co-trained LoRA is active, so bypassing the coupler isolates its contribution. On Gemma, that LoRA is inert (Section~\ref{sec:frozen}), so the bypassed arm coincides with the pretrained model and the contrast repeats the base comparison; we report those values as a consistency check. Table~\ref{tab:target} avoids the ambiguity entirely since no LoRA is active in the inference path on either backbone: bypassing the coupler there yields exactly the pretrained model, so the comparison against the base model is the enabled-versus-bypassed contrast on that exact checkpoint. Training the coupler alone, with no co-trained LoRA, gives the same picture on Qwen (seed 42): against the pretrained model, BLINK moves $+0.11$, Multi-view Reasoning $+1.50$ (2/0), the non-target multi-image population $0.00$, MMSI-Bench $+0.20$ and MindCube $-0.87$, against $-0.05$, $+0.75$, $-0.21$, $+0.10$ and $-0.10$ for the jointly trained run with the same seed.

\subsection{Component Ablations}
\label{sec:ablations}
Table~\ref{tab:ablations} removes one component at a time on Qwen, retraining with seed 42 and the \method{} recipe otherwise unchanged: the auxiliary loss, the relation branches, or the cross-view input, for which the reference view is replaced by the target view so that an identically sized, zero-initialized adapter receives no cross-view information. Every variant retains the pretrained model: none loses more than $0.9$ points on any benchmark or population, and the bypassed single-image categories remain unchanged in every case. Retention therefore does not depend on these components; the identity-initialized residual and the bypass, which no variant removes, are the elements all variants share. On the target category, the variants differ by at most three items, so at this scale, the ablations do not establish a target-task benefit specific to cross-view attention.

\begin{table}[t]
\caption{Component ablations on Qwen2.5-VL-3B (seed 42), minus the pretrained model, points. MVR: BLINK Multi-view Reasoning (discordant wins/losses); non-target: the seven other multi-image BLINK categories ($n\!=\!975$).\label{tab:ablations}}
\centering
\small
\begin{tabular}{lrrrrr}
\toprule
\textbf{Variant} & \textbf{BLINK} & \textbf{MVR} & \textbf{Non-target} & \textbf{MMSI} & \textbf{MindCube}\\
\midrule
\method{}            & $-0.05$ & $+0.75$ (2/1) & $-0.21$ & $+0.10$ & $-0.10$\\
Coupler only         & $+0.11$ & $+1.50$ (2/0) & $0.00$  & $+0.20$ & $-0.87$\\
No auxiliary loss    & $-0.21$ & $+0.75$ (1/0) & $-0.51$ & $+0.40$ & $-0.48$\\
No relation branches & $-0.26$ & $+1.50$ (2/0) & $-0.72$ & $+0.40$ & $-0.29$\\
No cross-view input  & $+0.05$ & $-0.75$ (0/1) & $+0.21$ & $+1.40$ & $-0.48$\\
\bottomrule
\end{tabular}
\end{table}

\subsection{Refinement Depth}
\label{sec:kdepth}
Because coupler weights are shared across iterations, $K$ can be varied at inference on a fixed checkpoint. Evaluating $K\in\{1,2,3,5\}$ on Qwen against the pretrained model under the same evaluator configuration gives BLINK accuracies of $48.71$, $48.92$, $48.40$, and $48.55$ against a base of $48.66$: at most $0.52$ points separate the four settings. On the target category, the trained value is highest ($44.36$, $43.61$, $45.11$, and $43.61$ against a base of $42.86$), at three discordant items against none, which at $n\!=\!133$ is within noise.

\subsection{Answer-Format Compliance}
\label{sec:format}
We measure compliance strictly: whether a prediction begins with an option letter. On Qwen, all three arms clear $99\%$ of BLINK items, so that the comparison is unaffected by formatting. On Gemma, the pretrained model and \method{} are compliant on $100\%$; LoRA drops to $82.2\%$, emitting strings such as \texttt{left} and \texttt{Box A} and shifting toward option A: among the items that each arm formats correctly, LoRA selects A on $79.96\%$ of BLINK questions against $53.60\%$ for the pretrained model. Restricted to the $1{,}562$ items where both base and LoRA satisfy the criterion, LoRA remains $7.87$ points below base, so the degradation is not confined to formatting failures. The evaluator maps \texttt{left} to option A, so the $44.36$ in Table~\ref{tab:collapse} reflects the model's answers rather than a parsing failure.

\subsection{Residual Scale}
\label{sec:scale}
The residual scale leaves zero within the first 5k steps and then settles at $0.0625$ on Gemma and $0.0024$ on Qwen (in the saved checkpoints, $0.0156$ at 5k and $0.0625$ from 10k to 45k on Gemma; $0.0024$ from 5k to 20k on Qwen; on the seed-42 Gemma run, $0.0156$ at 5k and $0.0625$ at 40k). The scale is stored in bfloat16, where updates smaller than the spacing between representable values are rounded away, so it can remain at a fixed value across checkpoints. A small scale does not mean an inactive module: \method{} differs from the pretrained model on 67 of 1,108 executing BLINK predictions on Qwen and 76 on Gemma, and on none of the 793 bypassed ones. Fewer of these are discordant (49 and 56); the remainder move between two incorrect answers. Under the matched control of Section~\ref{sec:matched}, where only the adapter path is toggled, 30 predictions change.

\section{Discussion}
\label{sec:limits}
The two backbones respond differently to the same adaptation recipe, though their training configurations are not identical (Section~\ref{sec:frozen}). On Gemma-4, LoRA costs $9.26$ BLINK points overall and $6.02$ on the target population itself, while \method{} costs $0.11$ in aggregate and moves the target by three net items ($+2.26$), a change that does not recur in the two additional seeds. On Qwen2.5-VL, where LoRA is close to harmless in aggregate, the two are much closer, and \method{}'s advantage is confined to MindCube, where LoRA drops $4.33$ points; on this backbone, the target category improves slightly in every run ($+1.50\pm0.75$ points over three runs).

The aggregate movement stays within $0.7$ points on every benchmark evaluated in the three runs of Table~\ref{tab:seeds}. Neither the convex gate of Section~\ref{sec:gate} nor the published systems of Table~\ref{tab:external} retain the pretrained model to that degree. The ablations of Section~\ref{sec:ablations} are consistent with this retention arising from the identity-initialized residual and the bypass, which they do not remove: it survives the removal of the auxiliary loss, the relation branches, and the cross-view input. Because it survives without cross-view input, we present \method{} as conservative adaptation; a capability gain specific to cross-view attention is not established.

\subsection{Limitations}
\method{} requires a strictly modular visual interface, and open-ended spatial tasks are not tested here; because the residual and the bypass act on the visual tokens independently of the output format, we expect the retention property to carry over, but whether LoRA's negative transfer and its mitigation appear in open-ended outputs remains untested. Our results come from three training runs of the central comparisons (Table~\ref{tab:seeds}; seeds vary initialization and dropout but not the data order) mainly at one learning rate, with benchmark-informed selection of the original checkpoints, and with a coupler larger than the LoRA it is compared against ($52$M to $82$M against $7.4$M to $9.1$M), although a capacity-matched LoRA collapses as well (Section~\ref{sec:collapse}). Three runs show that the small aggregate changes and the LoRA collapse hold, but do not establish a capability gain on the target task. The component ablations are single runs on Qwen and do not establish a target-task benefit specific to cross-view attention; higher learning rates for \method{}, additional models, and capacity sweeps are the natural next step.

\section{Conclusions}
LoRA fine-tuning on spatial data can induce severe negative transfer on a compact backbone under the training regime studied here: on Gemma-4, it degrades all five benchmarks, by $9.26$ to $10.67$ points on three of them, collapses answer-format compliance, and reduces the trained task itself to a constant answer. Adding trained parameters through an identity-initialized module over a frozen backbone avoids this in our runs: \method{} keeps aggregate accuracy on every benchmark within $0.7$ points of the pretrained model in each of the three runs of Table~\ref{tab:seeds} (ViewSpatialBench in the original runs only), although individual categories and the component ablations move further (Sections~\ref{sec:stability} and~\ref{sec:ablations}). It also exceeds LoRA by $3.94$ points on Qwen MindCube. These are small observed changes, not a formal equivalence. In the convex-gate comparison, the same coupler collapses toward a single answer option behind a convex gate and loses $12$ to $33$ points on appearance matching even when the gate is initialized near the pretrained path, while it stays close to the pretrained behavior behind the identity-initialized residual; this describes the two tested parameterizations under this recipe rather than a general property of either mixing rule. Both the small aggregate changes and the LoRA collapse hold over repeated training runs.

\vspace{6pt}

\authorcontributions{ Conceptualization, T.V.; methodology and software, T.V.; original draft preparation, T.V.; review and editing, all authors; supervision, G.W. All authors have read and agreed to the published version of the manuscript.}

\funding{This work was partly supported by the Natural Sciences and Engineering Research Council of
Canada (NSERC) Discovery Grants and DND/NSERC Discovery Grant Supplements under grant
nos.\ RGPIN-2026-05645 and DGDND-2026-05645.}

\institutionalreview{Not applicable.}

\informedconsent{Not applicable.}

\dataavailability{All benchmarks used in this study are publicly available through the EASI evaluation suite~\cite{li2025easi}, and the SAT training corpus is publicly available~\cite{ray2025sat}. Code and per-question predictions for all reported arms are openly available at \url{https://github.com/tejas1794/icva}; the result tables correspond to repository revision \texttt{483b53a}. Trained model checkpoints (357--469\,MB each) are not deposited because of their size and are available from the corresponding author on request.}

\conflictsofinterest{The authors declare no conflicts of interest.}

\abbreviations{Abbreviations}{
The following abbreviations are used in this manuscript:
\\

\noindent
\begin{tabular}{@{}ll}
CI & Confidence interval\\
I-CVA & Identity-initialized cross-view adaptation\\
LN & Layer normalization\\
LoRA & Low-rank adaptation\\
MHA & Multi-head attention\\
MLLM & Multimodal large language model\\
MLP & Multilayer perceptron\\
QLoRA & Quantized low-rank adaptation\\
SFT & Supervised fine-tuning
\end{tabular}
}

\begin{adjustwidth}{-\extralength}{0cm}
\reftitle{References}
\externalbibliography{yes}
\bibliography{main}
\PublishersNote{}
\end{adjustwidth}
\end{document}